\documentclass[letterpaper]{article} % DO NOT CHANGE THIS
\PassOptionsToPackage{table}{xcolor}
\usepackage{aaai2027}  % DO NOT CHANGE THIS
\usepackage[hyphens]{url}  % DO NOT CHANGE THIS
\usepackage{graphicx} % DO NOT CHANGE THIS
\usepackage{natbib}  % DO NOT CHANGE THIS AND DO NOT ADD ANY OPTIONS TO IT
\usepackage{caption} % DO NOT CHANGE THIS AND DO NOT ADD ANY OPTIONS TO IT
\usepackage{amsmath}
\usepackage{amssymb}
\usepackage{booktabs}
\usepackage{multirow}

\title{R\textsuperscript{2}-PolGS: High-Fidelity Polarimetric Splatting via Roughness-Guided Illumination and Residual-Progressive Densification}
\author{
    Ruihao Chen\textsuperscript{\rm 1},
    Jiahao Luo\textsuperscript{\rm 1},
    Zhou Liu\textsuperscript{\rm 2},
    Xiaoli Liu\textsuperscript{\rm 1},
    Zhangji Lu\textsuperscript{\rm 1}\corresponding
}
\affiliations{
    \textsuperscript{\rm 1}Shenzhen University, Shenzhen, China\\
    \textsuperscript{\rm 2}Guangdong Laboratory of Artificial Intelligence and Digital Economy (SZ)\\
    2510232103@mails.szu.edu.cn, 2023270114@email.szu.edu.cn, liuzhou@gml.ac.cn,\\
    lxl@szu.edu.cn, zjlu@szu.edu.cn
}

\ifdefined\pdfminorversion\pdfminorversion=7\relax\fi
\begin{document}

\maketitle

\begin{abstract}
3D Gaussian Splatting (3DGS) has emerged as a powerful paradigm for novel view synthesis. However, recovering accurate shape on reflective surfaces remains challenging due to intricate light-surface interactions and the lack of geometric constraints. While polarimetric imaging provides physical cues for surface normal estimation, existing polarimetric 3DGS methods still face limitations. Their specular illumination model relies on idealized assumptions that ignore surface roughness, and their densification strategy fails to capture high-frequency details effectively. To overcome these limitations, we propose R$^{2}$-PolGS, a polarimetric Gaussian splatting framework for high-fidelity reflective surface reconstruction. Specifically, we develop a Roughness-Guided Level-of-Detail Illumination (R-LOD) model that leverages mipmap environment maps to dynamically sample different LOD based on learned per-surfel roughness, thereby achieving appearance factorization. Furthermore, we introduce a polarized RPM-Surfel densification strategy that incorporates Residual-driven densification, Progressive gradient thresholding, and Multi-level polarimetric guidance, enabling adaptive recovery of micro-geometry details. Extensive experiments on synthetic and real-world datasets demonstrate that our method achieves state-of-the-art rendering quality and notably narrows the geometric gap to implicit polarization reconstruction methods on reflective surfaces, in about 10 minutes of training. 
\end{abstract}

\section{Introduction}
High-fidelity 3D scene reconstruction from multi-view images is a fundamental task in computer graphics, underpinning immersive applications such as augmented and virtual reality (AR/VR) \cite{deng2022fovnerf, ye2021superplane}, autonomous driving~\cite{cho2025vrdrive}, and robotic navigation~\cite{miao2024volumetric}. However, reconstructing reflective surfaces remains challenging due to intricate light-surface interactions and the lack of geometric constraints.

Existing approaches for reflective surface reconstruction fall into several categories. Implicit neural methods such as Ref-NeRF~\cite{verbin2022refnerf} and NeRO~\cite{liu2023nero} recover impressive geometric accuracy on reflective surfaces but incur high computational costs and slow training. Signed Distance Field (SDF) based methods achieve high-quality reconstruction at the cost of prohibitively slow optimization. While 3D Gaussian Splatting (3DGS) offers fast novel view rendering, most explicit 3DGS-based methods target diffuse surfaces and struggle with high-frequency details, particularly the specular properties of complex materials. Recent approaches such as 3DGS-DR and Spec-Gaussian \cite{ye2024deferredreflection, yang2024specgaussian} attempt to decouple diffuse and specular components through structured radiance factorization. Despite their efficiency, these RGB-based explicit methods still face challenges in estimating robust reflective surfaces due to the lack of geometric constraints. 

To address geometric ambiguity, polarimetric imaging has been widely adopted for reflective surface reconstruction \cite{Li2024NeISF, dave2022pandora, Cao2023MVAS, Han2024NeRSP}. The polarimetric cues impose physical constraints on surface normal estimation. While achieving promising results, existing frameworks rely on implicit neural representations, limiting their efficiency. To enable fast reconstruction, Polarimetric 3DGS (PolGS)~\cite{han2025polgs} incorporates polarimetric cues into 3DGS pipeline, achieving fast and accurate reflective surface reconstruction. Nevertheless, for complex glossy materials, PolGS still struggles with high-fidelity reconstruction due to two fundamental limitations in its illumination modeling and densification. 

For illumination modeling, PolGS queries specular reflections from a single-resolution CubeMap. This enforces an ideal specular assumption that ignores microfacet roughness. Consequently, it fails to capture the spatial variance of specular reflections, entangling incident illumination with material attributes. For densification, PolGS adopts the heuristic densification approach~\cite{dai2024gaussiansurfels}. Recent analysis on detail recovery~\cite{ye2024absgs} reveals that relying on naive view-space gradient thresholds causes gradient collision. This prevents adaptive capacity allocation in high-frequency regions, leading to either under-reconstruction of delicate details or over-reconstruction artifacts on intricate reflective surfaces.

To address these limitations, we propose R$^{2}$-PolGS, a polarimetric Gaussian splatting framework for high-fidelity reflective surface reconstruction. For illumination modeling, we jointly optimize per-surfel microfacet roughness with a hierarchical multi-resolution environment map, where the learned roughness dynamically dictates different LOD sampling, adaptively blending sharp highlights and blurred reflections. For densification, we incorporate a residual split approach with progressive gradient thresholding and multi-level polarimetric hierarchical guidance into PolGS, enabling efficient recovery of high-frequency geometric details.

By integrating these two modules, R\textsuperscript{2}-PolGS enables fast and high-fidelity reconstruction of reflective surfaces, yielding superior novel view synthesis and precise surface normal recovery. Our contributions are summarized as follows:
\begin{itemize}
    \item We introduce a roughness-guided LOD illumination (R-LOD) model using continuous LOD queries on hierarchical environment maps to achieve roughness-dependent appearance factorization under complex lighting. 

    \item We present a polarized RPM-Surfel densification strategy, including residual-driven densification, progressive gradient thresholding, and multi-level polarimetric hierarchical guidance, which adaptively recovers rich details and missing geometry.

    \item Our approach achieves superior rendering quality and substantially narrows the surface normal recovery gap to SDF-based polarization methods for reflective surface reconstruction, while retaining real-time efficiency. 
\end{itemize}

\section{Related Works}

\noindent\textbf{Gaussian Splatting for 3D Reconstruction.} The emergence of 3D Gaussian Splatting (3DGS)~\cite{kerbl2023gaussiansplatting} has established an explicit alternative to neural radiance fields, yet without explicit geometric constraints it struggles to extract accurate object surfaces in shape reconstruction.

To enhance geometric fidelity, subsequent works refine Gaussian primitives for better surface alignment. SuGaR~\cite{guedon2024sugar} projects 3D Gaussians onto 2D ellipses, enabling high-quality mesh extraction via Poisson reconstruction. Gaussian Surfels~\cite{dai2024gaussiansurfels} flattens 3D ellipsoids into 2D surfels with depth-normal consistency losses. Similarly, 2D Gaussian Splatting~\cite{huang20242dgs} models scenes utilizing 2D oriented disks instead of 3D volumes, which efficiently guarantees multi-view geometric consistency for precise meshes. NeuSG~\cite{chen2023neusg} and GSDF~\cite{yu2024gsdf} hybridize 3DGS with neural SDFs to supervise geometry. For reflective surface reconstruction, subsequent developments include: Re-3DGS~\cite{gao2024relightable} equips Gaussian primitives with physical BRDF parameters and introduces point-based ray tracing to explicitly decouple materials from illumination; 3DGS-DR~\cite{ye2024deferredreflection} designs a deferred shading pipeline for efficient specular rendering, while Ref-GS~\cite{zhang2025refgs} proposes directional light factorization for 2D Gaussians, enabling high-fidelity geometry recovery. 

\noindent\textbf{Polarimetric 3D Reconstruction.} Polarimetric information provides physical constraints for 3D reconstruction. Shape from Polarization (SfP) \cite{ba2020deepshape, baek2018simultaneous, deschaintre2021deeppolarization, lei2022shapefrompol, li2024deeppolcue, lyu2023shapefromp, lyu2024sfpuel, miyazaki2003polarization, smith2018height, yang2024gnerppol} estimates surface normals from polarized images under diverse lighting conditions, including a single distant source \cite{lyu2023shapefromp, smith2018height} or general ambient illumination \cite{ba2020deepshape, lei2022shapefrompol}. To address the ill-constrained single view setting, multi-view polarimetric reconstruction approaches \cite{cui2017polarimetricstereo, zhao2022PMVIR} resolve the intrinsic $\pi$ and $\pi/2$ ambiguities of the angle of polarization (AoP) through multi-view consistency. PANDORA~\cite{dave2022pandora} marks the first successful integration of polarized images into neural 3D reconstruction via a polarized BRDF model. Several implicit neural methods further explore polarization cues for more robust reconstruction and rendering. PISR~\cite{chen2024pisr} accelerates accurate surface reconstruction via multi-resolution hash-grid encoded neural SDFs regularized by a geometric polarimetric loss. NeISF~\cite{Li2024NeISF} employs polarization cues to explicitly model multi-bounce inter-reflections of polarized light. NeRSP~\cite{Han2024NeRSP} enables high-fidelity reflective shape reconstruction from sparse views through photometric and geometric cues from polarized images.  

In contrast to implicit neural representations, PolGS~\cite{han2025polgs} introduces polarimetric constraints into the Gaussian splatting framework, achieving fast and accurate reconstruction for challenging reflective materials.

\section{Method}

\begin{figure*}[t]
  \centering
  \includegraphics[width=0.95\linewidth]{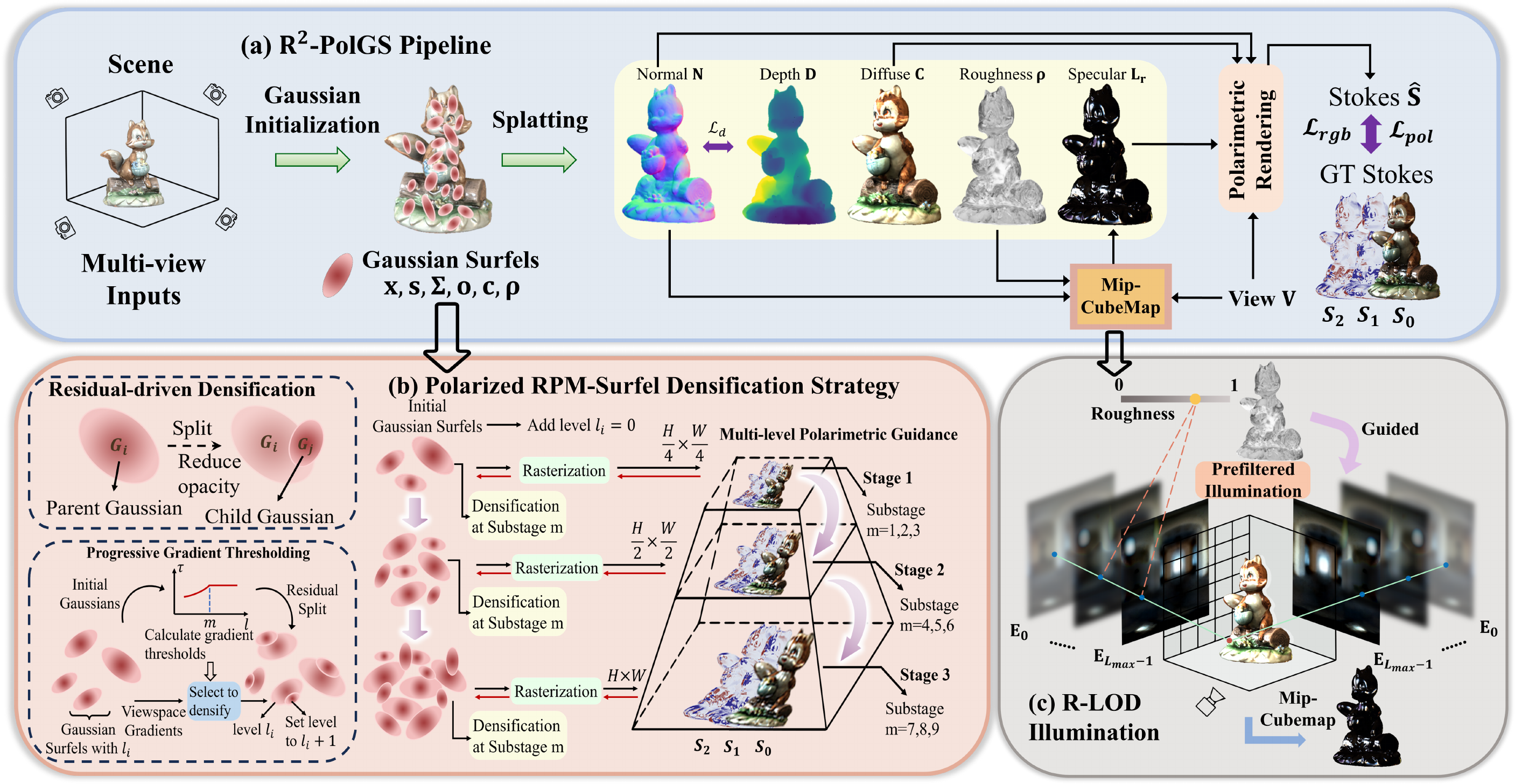}
  \caption{Overview of R\textsuperscript{2}-PolGS. (a) R\textsuperscript{2}-PolGS optimizes Gaussian surfels with a polarized RPM-Surfel densification strategy, rendering Stokes images $\hat{\mathbf{s}}$ by decomposing radiance into diffuse color $\mathbf{C}$ and specular color $\mathbf{L}_r$ via a R-LOD illumination model, under polarimetric supervision. (b) Our strategy incorporates residual-driven densification, progressive gradient thresholding, and multi-level polarimetric guidance for adaptive micro-geometry details recovery. (c) R-LOD leverages per-surfel roughness to dynamically query hierarchical environment maps, controlling the sharpness of specular reflections.} 
  \label{fig:pipeline}
\end{figure*}

\subsection{Preliminaries}
\label{sec:preliminaries}

\textbf{Gaussian Surfels.} We build on PolGS~\cite{han2025polgs}, which adopts Gaussian Surfels~\cite{dai2024gaussiansurfels} to better represent surface normals for reflection reconstruction. Similar to the 3DGS~\cite{kerbl2023gaussiansplatting}, each Gaussian surfel $G_i$ is parameterized as a set $\{G_i=\{x_i,s_i,r_i,o_i,C_i\}|i\in N\}$, where $x_i \in \mathbb{R}^3$ is the center location of Gaussian, $s_i=[s_i^x,s_i^y,0]^{\text{T}} \in \mathbb{R}^3$ denotes the scaling vector of the Gaussian surfel (z-component set to 0 for 2D flattening), $r_i \in \mathbb{R}^4$ represents the rotation quaternion, opacity $o_i \in \mathbb{R}$, $C_i\in \mathbb{R}^k$ is formulated via spherical harmonics (SH) coefficients. With these attributes, a 2D Gaussian can be written as: 
\begin{equation}
G ( \mathbf{x} ; \mathbf{x}_{i} , \Sigma_{i} )=\operatorname{e x p} (-\frac{1}{2} ( \mathbf{x}-\mathbf{x}_{i} )^{\top} \Sigma_{i}^{-1} ( \mathbf{x}-\mathbf{x}_{i} ) ),
\end{equation}
where the covariance $\sum_{i}$ is derived from $r_{i}$ and $s_{i}$. Each Gaussian kernel is projected to the image plane as \( G^{\prime}(\mathbf{u};\mathbf{u}_{i},\Sigma_{i}^{\prime}) \) in 2D ray space~\cite{zwicker2002ewa}: 
\begin{equation}
    \Sigma_{i}^{\prime}=( {\bf J}_{k} {\bf W}_{k} \Sigma_{i} {\bf W}_{k}^{\top} {\bf J}_{k}^{\top} ) [ : 2 , : 2 ],
\end{equation}
where $\mathbf{W}_k$ denotes the view transformation matrix and $\mathbf{J}_k$ is the affine Jacobian approximation of the projective transformation. Pixel color $u$ is accumulated via alpha-blending weight $\alpha_i$:
\begin{equation}
    \begin{gathered}
        C = \sum_{i=0}^{n} T_i \alpha_i c_i, \quad T_i = \prod_{j=0}^{i-1} (1 - \alpha_j), \\
        \alpha_i = G'(u; u_i, \Sigma_i') o_i.
    \end{gathered}
\end{equation}

Additionally, per-pixel depth ${\tilde{D}}$ and normal ${\tilde{N}}$ are obtained similarly via Gaussian splatting with alpha-blending:
\begin{equation}
    \begin{aligned}
    \tilde{D} &= \frac{1} {1-T_{n+1}} \sum_{i=0}^{n} T_{i} \alpha_{i} d_{i} ( u ), \\
    \tilde{N} &= \frac{1} {1-T_{n+1}} \sum_{i=0}^{n} T_{i} \alpha_{i} R_{i} [ : , 2 ].
    \end{aligned}
\end{equation}
$1 / \left( 1 \!-\! T_{_{n+1}} \right)$ normalizes the blending weight $T_{i} \alpha_{i}$. The depth of pixel ${u}$ for each Gaussian kernel ${i}$ is calculated via ray-ellipsoid intersection.

\noindent\textbf{Polarimetric Reflection Model.} A polarization camera captures four different polarized angles of images denoted as: $I=\{ I_0, I_{45}, I_{90}, I_{135} \}$. Let the Stokes vector be $S=\! \left[ s_{_{0}} , s_{_{1}} , s_{_{2}} , s_{_{3}} \right]$, where 
\begin{align}
    s_0 &= \tfrac{1}{2}(I_0 + I_{45} + I_{90} + I_{135}), \nonumber \\
    s_1 &= I_0 - I_{90}, \quad s_2 = I_{45} - I_{135}.
\end{align}

Under the assumption of unpolarized environmental illumination, the incident Stokes vector for a light direction $\boldsymbol\omega$ can be formulated as: $\mathbf{s}_{i} ( \boldsymbol{\omega} )=L ( \boldsymbol{\omega} ) [ 1 , 0 , 0 , 0 ]^{\top}$, where $L ( \boldsymbol\omega)$ is the incident radiance~\cite{Han2024NeRSP,dave2022pandora}. The reflection process of outgoing light is modeled by a $4 \times 4$ Mueller matrix $\mathbf{H}$, which is decomposed by the polarized BRDF (pBRDF)~\cite{baek2018simultaneous} model into a diffuse
term $\mathbf{H}_{d}$ and a specular term $\mathbf{H}_{s}$. For a given view direction $\mathbf{v}$, the outgoing Stokes vector $\mathbf{s} ( \mathbf{v} )$ is obtained by integrating over the domain $\boldsymbol{\Omega}$:

\begin{equation}
\begin{aligned} {\mathbf{s} ( \mathbf{v} )} & {{}=\int_{\Omega} \mathbf{H}_{d} \mathbf{s}_{i} (\boldsymbol{\omega}) \ d \boldsymbol{\omega}+\int_{\Omega} \mathbf{H}_{s} \mathbf{s}_{i} (\boldsymbol{\omega}) \ d \boldsymbol{\omega} .}  \end{aligned}
\end{equation}

As derived in NeRSP~\cite{Han2024NeRSP} and PolGS~\cite{han2025polgs}, we further simplify the output Stokes vector as:
\begin{equation}
    \mathbf{s} ( \mathbf{v} )=L_{d} \left[ \begin{matrix} {T_{o}^{+}} \\ {T_{o}^{-} \operatorname{c o s} ( 2 \phi_{n} )} \\ {-T_{o}^{-} \operatorname{s i n} ( 2 \phi_{n} )} \\ {0} \\ \end{matrix} \right]+L_{s} \left[ \begin{matrix} {R^{+}} \\ {R^{-} \operatorname{c o s} ( 2 \phi_{h} )} \\ {-R^{-} \operatorname{s i n} ( 2 \phi_{h} )} \\ {0} \\ \end{matrix} \right] .
\end{equation}

Specifically, diffuse radiance $L_{d}$ is modeled as $L_{d}=\int_{\Omega} \rho_d \boldsymbol{L} ( \boldsymbol\omega) \boldsymbol\omega^{\top} \mathbf n \, T_{i}^{+} T_{i}^{-} \, d \boldsymbol\omega$, with intrinsic diffuse albedo $\rho_d$, surface normal $\mathbf{n}$, Fresnel transmission coefficients $T_{i , o}^{+}$ and $T_{i , o}^{-}$~\cite{baek2018simultaneous}, and the incident azimuth angle $\phi_{n}$.

Correspondingly, the specular radiance is $L_{s}=\int_{\Omega} \boldsymbol{L} ( \boldsymbol\omega) \frac{D G} {4 \mathbf{n}^{\top} \mathbf{v}} \, d \boldsymbol\omega$, depending on the Fresnel reflection coefficients $R^{+} , R^{-}$~\cite{baek2018simultaneous}, the incident azimuth angle $\phi_{h}$, and the half-vector defined as $\mathbf{h}=\frac{\boldsymbol{\omega}+\mathbf{v}} {\Vert\boldsymbol{\omega}+\mathbf{v} \Vert_{2}^{2}} .$ $D$ and $G$ characterize the normal distribution function and shadowing term in the Microfacet model~\cite{walter2007microfacet}.

\subsection{Roughness-Guided LOD Illumination}
\label{sec:r-lod}

Accurate modeling of reflective surfaces requires integrating the incident radiance weighted by a microfacet BRDF formulation over the hemisphere. Prior polarimetric Gaussian splatting~\cite{han2025polgs} calculates reflected specular radiance by assuming a simple Normal Distribution Function (NDF), degrading all materials into ideal specular reflection queried from a single-resolution Cubemap. 

To overcome this, we introduce a roughness-guided Mip-Cubemap illumination based on a physically grounded prefiltered NDF approximation, which modulates the surface reflection parameterized by material roughness, as shown in Fig.~\ref{fig:pipeline} (c). Specifically, we integrate an explicit microfacet roughness parameter $\rho\in[ 0 , 1 ]$ into each Gaussian surface and accumulate these values into a dense surface roughness map that captures the roughness variations of the object surface during rasterization. Thus, the reflected specular radiance is represented as $L_s = \int_{\Omega} \boldsymbol{L}(\boldsymbol{\omega}) \frac{D(\rho) G}{4 \mathbf{n}^\top \mathbf{v}} \, d\boldsymbol{\omega}$. To model prefiltered environmental illumination for direct specular reflection, we replace the single-resolution cubemap adopted in PolGS~\cite{han2025polgs} and 3DGS-DR~\cite{ye2024deferredreflection} with an optimized hierarchical neural environment map (Mip-Cubemap) denoted as $\mathcal{E} = \left\{ E_0, E_1, \ldots, E_L, \ldots, E_{L_{\max} - 1} \right\}$, where $L_{\max}$ is the total number of LOD levels in the Mip-Cubemap and the environment map layer of $E_{L}$ is ${2^{L}}$ of the base cubemap resolution. Coarser LOD levels encode increasingly blurred illumination, corresponding to broader specular lobes from higher roughness, while finer levels retain sharp, high-frequency details for glossy reflections. The continuous LOD index $\ell( \rho)$ is mapped by roughness ${\rho}$~\cite{burley2012} as:
\begin{equation}
    \ell(\rho) = (1 - \rho^2) \cdot (L_{\max} - 1) .
\end{equation}

Prefiltered illumination is then obtained via trilinear sampling of the Mip-Cubemap over direction and the LOD level to suppress mip-band artifacts. Finally, we linearly interpolate the radiance across the two adjacent discrete LOD levels:
\begin{equation}
    L_{S}^{p r e}=( 1 \!-\! w ) . E ( \boldsymbol{\omega_{_r}} , \ell_{_{l o w}} ) \!+\! w . E ( \boldsymbol{\omega_{_r}} , \ell_{_{h i g h}} ) .
\end{equation}
where $\ell_{\text{low}} = \lfloor \ell(\rho) \rfloor$ and $\ell_{\text{high}} = \lfloor \ell(\rho) \rfloor + 1$ indicate the indices of the adjacent blurrier and sharper mipmap levels, respectively, $\lfloor \cdot \rfloor$ denotes the floor operation. $w \! \in\! [ 0 , 1 ]$ is the blending weight between adjacent LOD levels, and $E ( \boldsymbol{\omega_{r}} , \ell)$ represents the specular radiance queried from the environment map at reflection direction $\boldsymbol{\omega_{r}}$ and LOD level $\ell$. By leveraging a Mip-Cubemap prefiltered illumination mechanism, our method implicitly embeds roughness-guided lobe shaping into the specular rendering, thereby modeling light-surface interaction without explicit angular integration.

\subsection{Polarized RPM-Surfel Densification Strategy}
\label{sec:rpm}

The densification operation in PolGS~\cite{han2025polgs} heavily relies on a static view-space positional gradient threshold, which leads to missing geometric appearance and blurry rendering quality. To recover micro-geometry details on complex reflective surfaces, we propose the \textit{Polarized RPM-Surfel Densification Strategy}, as illustrated in Fig.~\ref{fig:pipeline} (b), which extends the residual densification concept of ResGS~\cite{lyu2025resgs} with these key advancements: (1) a residual-driven split adapted to 2D Gaussian surfels to maintain surface-aligned geometric consistency; (2) a progressive gradient thresholding mechanism that aligns densification with our coarse‑to‑fine polarimetric training; (3) a multi‑level polarimetric hierarchical guidance that introduces polarization‑specific geometric constraints.

\begin{figure*}[htbp]
  \centering
  \includegraphics[width=0.9\linewidth]{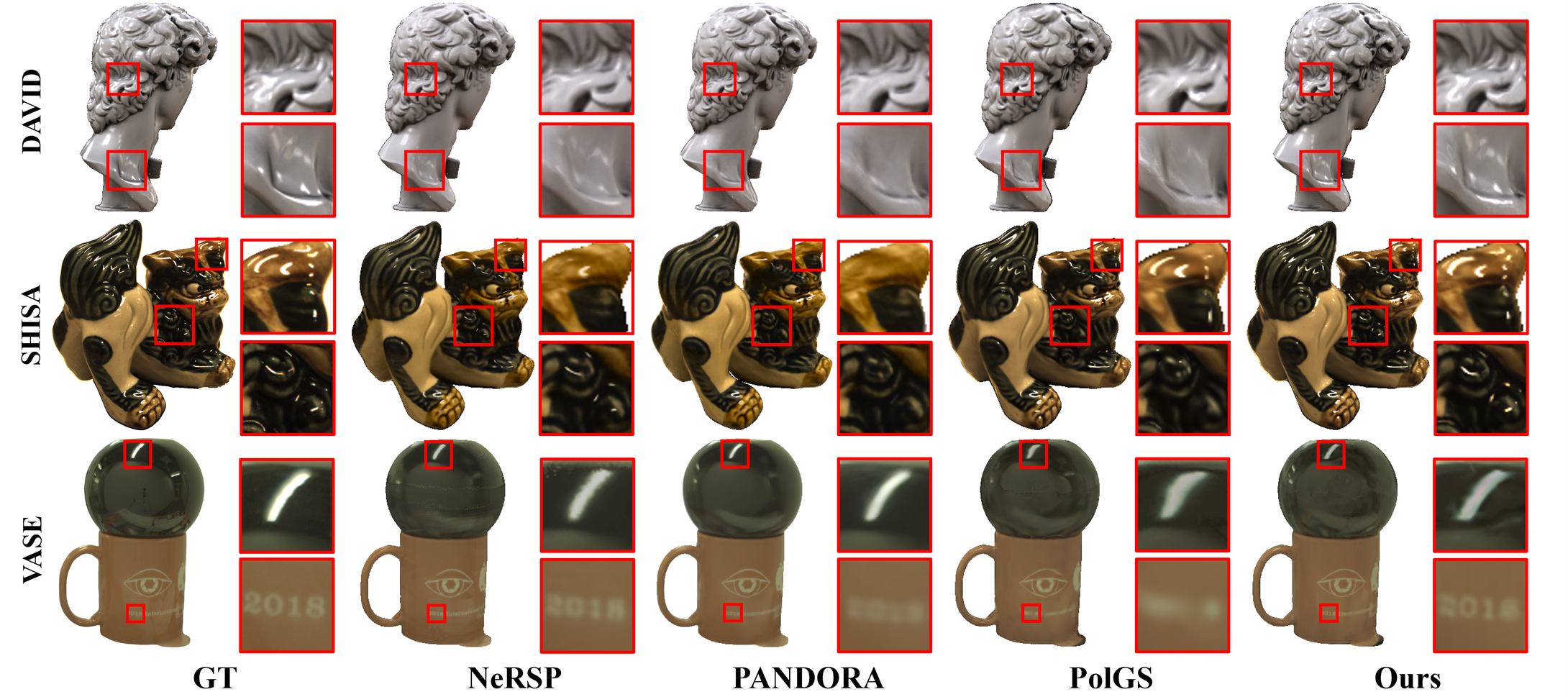}
  \caption{Rendering quality comparisons of our method with state-of-the-art methods on SMVP3D~\cite{Han2024NeRSP}, RMVP3D~\cite{Han2024NeRSP}, and PANDORA~\cite{dave2022pandora}. Our approach recovers more faithful specular highlights and acquires finer high-frequency texture details.}
  \label{fig:rendering_comparison}
\end{figure*}

\paragraph{Residual-driven Densification.}
We replace the core densification strategy with residual split densification through generating a residual Gaussian for each Gaussian surfel to effectively capture fine-grained details in challenging regions. For a parent Gaussian surfel $G_{i}$, a downscaled child Gaussian $G_{j}$ is replicated by sampling the mean $\boldsymbol{\mu}_{j} \sim\boldsymbol{N} ( \boldsymbol{\mu}_{i} , \boldsymbol{\Sigma}_{i} )$ from the PDF of the original covariance matrix $\Sigma_{i}$, while inheriting opacity $o_j=o_i$, rotation $r_j=r_i$, roughness $\rho_j=\rho_i$, and spherical harmonics coefficients $C_j=C_i$ from the parent Gaussian $G_i$. The scale matrix $S_{j}$ is downscaled by a predefined factor $\lambda_{s}$ defined as: ${\it S}_{j}=\frac{S_{i}} {\lambda_{s}} \, .$ To mitigate density accumulation at Gaussian surfels overlap areas, the opacity reduction of the parent Gaussian is modulated by a predefined decay coefficient $\gamma$ represented as: $o_{i}^{\prime}=\gamma o_{i} \, .$ Our residual split mechanism adaptively achieves intricate shape fitting of the reflective surface without the trade-off between detail recovery and geometric appearance. Furthermore, our approach significantly reduces Gaussian redundancy via progressively allocating coarse surfels to texture-less regions and fine-grained surfels to high-frequency geometric areas. 

\paragraph{Multi-level Polarimetric Hierarchical Guidance.}
To further enhance training robustness, we implement a coarse-to-fine spatial guidance schedule with multi-resolution polarimetric supervision, which gradually incorporates multi-scale polarimetric geometric constraints to refine scene representation. Specifically, we construct a hierarchical polarimetric image pyramid $\left\{\boldsymbol{S}_{l} \right\}_{l=1}^{L}$ with $L$ layers, where each layer consists of Stokes images $s=\left\{\boldsymbol{s}_{0} , \boldsymbol{s}_{1} , \boldsymbol{s}_{2} \right\} .$ $S_{l}$ denotes the set of unpolarized and polarized image pairs across all input views $\mathit{V}$, while $S_L$ corresponds to the original input images. Then, we define each layer ${l}$ as: \( S_l = \{ P_{l}^{v} \}_{v \in V} \). For a given view ${v}$ of the $l^{t h}$ layer, $P_{l}^{v}$ represents all the images at view ${v}$ . The resolution of $P_{l}^{v}$ at the $l^{t h}$ layer $( H_{l}^{v} , W_{l}^{v} )$ is designed as half the resolution of layer $l+1$, corresponding to:
\begin{equation}
    ( H_{l}^{v} , W_{l}^{v} ) \, {=} \, ( \frac{H_{L}^{v}} {2^{L-l}} , \frac{W_{L}^{v}} {2^{L-l}} ) \, , \, \, \, \, l=\, 1 , 2 . . . L \, .
\end{equation}
$( H_{L}^{v} , W_{L}^{v} )$ is the original resolution of $P_{L}^{v}$ . Accordingly, the optimization is performed through $L$ successive stages, coupled with residual-driven densification, where the Gaussian surfels are supervised by the $l$-th layer polarimetric images at the corresponding $l$-th stage. This polarimetric hierarchical guidance enables the model to first establish a robust global geometric appearance from low-frequency components of the object at an early stage with lower image resolution. Subsequently, the optimization progressively incorporates high-frequency polarimetric cues to refine details of reflective surfaces when the image resolution gradually increases.

\paragraph{Progressive Gradient Thresholding.}
For our residual-driven densification, each newly generated Gaussian surfel is finer-grained than the original primitive, better capturing geometric details. To decouple coarse geometry from fine appearance learning and align optimization with the multi-level polarimetric hierarchical guidance, we introduce Progressive Gradient Thresholding which dynamically adjusts densification thresholds based on surfels selection and training progression. Therefore, we augment each Gaussian surfel $G_{i}$ with a discrete fineness level $l_{i}$ for tracking the densified surfels, where $l_{i}$ of all the surfels are initialized to $0$ defined as base level . When a surfel $G_{i}$ with level $l_{i}$ is selected for residual split, the newly created surfel is assigned a level $l_{j}$ denoted as $l_j = l_i + 1$. This attribute enables the related surfels to possess smaller scales and represent finer surface structures as the level grows.

Each stage of the polarimetric image pyramid is further divided into $M$ substages, yielding $L \times M$ substages in total. The current substage $m$ marks the progressive refinement degree of scene geometry. Thus, the progressive threshold ${\tau}_{m , i}$, which determines the densification requirement for a Gaussian surfel $G_{i}$ at the $m$-th substage, is represented as:
\begin{equation}
    {\tau}_{{}_{m , i}}=\begin{cases} {\tau, l_{i} \geq m ,} \\ {\cfrac{\tau} {\alpha^{m-l_{i}}} , l_{i} < m ,} \\ \end{cases}
\end{equation}
where ${\tau}$ is the base gradient threshold and $\alpha > 1$ controls the aggressiveness of the progressive densification. Early-stage densification prioritizes lower-level Gaussian surfels, with higher-level splits progressively incorporated at subsequent substages, efficiently resolving the coverage-detail trade-off through polarimetric-guided coarse-to-fine refinement.

\subsection{Training Objective}
\label{sec:optimization}
We optimize our model using multiple loss functions to supervise the photometric appearance and surface geometric consistency. Stokes rendering supervision includes the unpolarized image ($s_0$) rendering loss $\mathcal{L}_{r g b}$ ~\cite{kerbl2023gaussiansplatting} and the polarized images ($s_{1} , s_{2}$) rendering loss $\mathcal{L}_{p o l}$ ~\cite{han2025polgs}. The two loss terms are formally defined as:
\begin{equation}
    \mathcal{L}_{\text{rgb}} = \lambda \cdot L_1(s_0, \hat{s}_0) + (1 - \lambda) \cdot L_{D S S I M}(s_0, \hat{s}_0),
\end{equation}
\begin{equation}
    \mathcal{L}_{\text{pol}} = L_1(s_1, \hat{s}_1) + L_1(s_2, \hat{s}_2),
\end{equation}
where $\lambda=0.8$ in our training. We also use the binary cross-entropy mask consistency loss $\mathcal{L}_{m} = \Sigma \, \mathrm{BCE}(\mathbf{M}, \hat{\mathbf{M}})$ for precise object 
rendering. $\mathcal{L}_{o} = \Sigma \, \exp(-20\,(o_i - 0.5)^2)$ is the opacity regularization loss to encourage opacities toward 0 or 1 for compact surface representation. For geometry, we introduce the depth-normal consistency loss $\mathcal{L}_{d}$~\cite{dai2024gaussiansurfels} to enhance alignment between the rendered depth and normal of the scene, as:
\begin{equation}
    \mathcal{L}_{d}=1-\hat{\mathbf{N}} \cdot N ( V ( \hat{\mathbf{D}} ) ) ,
\end{equation}
where $V ( \cdot)$ transforms each pixel and its depth to a 3D point and $N ( \cdot)$ computes the normal of adjacent points. In total, the full training loss function is
\begin{equation}
    {\mathcal L}={\mathcal L}_{r g b}+\lambda_{1} {\mathcal L}_{p o l}+\lambda_{2} {\mathcal L}_{m}+\lambda_{3} {\mathcal L}_{o}+\lambda_{4} {\mathcal L}_{d} ,
\end{equation}
where we set $\lambda_{1} = 1$, $\lambda_{2} = 0.1$, $\lambda_{3} = 0.01$, $\lambda_{4}=0 . 0 1 + 0 . 1 \cdot( i t e r a t i o n / 1 5 0 0 0 )$.

\section{Experiments}

\begin{figure*}[t]
  \centering
  \includegraphics[width=0.85\linewidth]{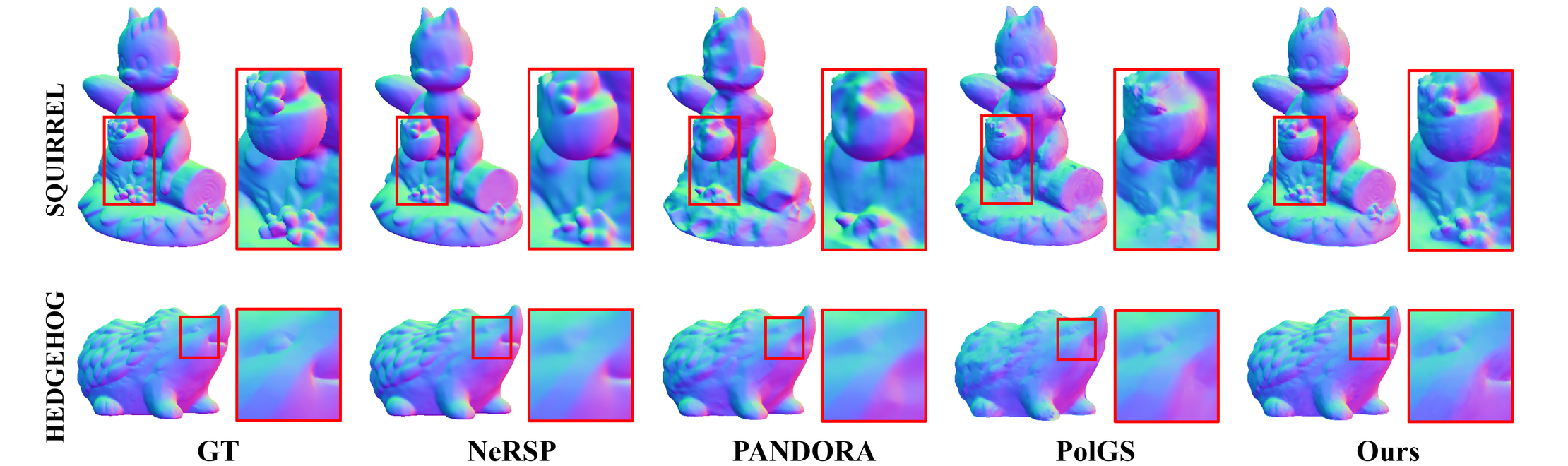}
  \caption{Qualitative comparisons of surface normal on SMVP3D~\cite{Han2024NeRSP}, where our method successfully captures intricate micro-geometry variations compared to PolGS and significantly narrows the gap to implicit-based methods.}
  \label{fig:normal_comparison}
\end{figure*}

\begin{table*}[t]
\centering
\small
\setlength{\tabcolsep}{1.5pt}
\renewcommand{\arraystretch}{1.0}
\setlength{\aboverulesep}{0pt}
\setlength{\belowrulesep}{0pt}

\begin{tabular}{l ccc ccc ccc ccc ccc | ccc}
\toprule
\multicolumn{1}{c}{\multirow{3}{*}{\textbf{Method}}}
& \multicolumn{15}{c|}{\textbf{SMVP3D}~\cite{Han2024NeRSP}}
& \multicolumn{3}{c}{\multirow{2}{*}{\textbf{Mean}}} \\
\cmidrule(lr){2-16}

& \multicolumn{3}{c}{\textbf{SQUIRREL}}
& \multicolumn{3}{c}{\textbf{SNAIL}}
& \multicolumn{3}{c}{\textbf{DAVID}}
& \multicolumn{3}{c}{\textbf{HEDGEHOG}}
& \multicolumn{3}{c|}{\textbf{DRAGON}}
& \multicolumn{3}{c}{} \\
\cmidrule(lr){2-4} \cmidrule(lr){5-7} \cmidrule(lr){8-10} \cmidrule(lr){11-13} \cmidrule(lr){14-16}

& PSNR & SSIM & LPIPS
& PSNR & SSIM & LPIPS
& PSNR & SSIM & LPIPS
& PSNR & SSIM & LPIPS
& PSNR & SSIM & LPIPS
& PSNR & SSIM & LPIPS \\
\midrule

PANDORA
& 18.95 & 0.764 & 0.087
& 27.70 & 0.887 & 0.093
& 24.03 & 0.842 & 0.052
& 23.26 & 0.846 & 0.072
& 24.35 & \cellcolor{yellow!25}0.803 & \cellcolor{yellow!25}0.063
& 23.66 & 0.829 & 0.073 \\

NeRSP
& \cellcolor{yellow!25}23.70 & \cellcolor{yellow!25}0.856 & \cellcolor{yellow!25}0.056
& \cellcolor{yellow!25}31.42 & \cellcolor{yellow!25}0.908 & \cellcolor{yellow!25}0.081
& \cellcolor{red!25}30.69 & \cellcolor{yellow!25}0.905 & \cellcolor{yellow!25}0.035
& \cellcolor{yellow!25}27.80 & \cellcolor{yellow!25}0.879 & \cellcolor{yellow!25}0.057
& \cellcolor{yellow!25}26.53 & 0.796 & \cellcolor{red!25}0.062
& \cellcolor{red!25}28.03 & \cellcolor{yellow!25}0.869 & \cellcolor{yellow!25}0.058 \\

PolGS
& 20.81 & 0.816 & 0.079
& 30.18 & 0.886 & 0.110
& 24.02 & 0.853 & 0.049
& 23.30 & 0.818 & 0.090
& 25.05 & 0.738 & 0.115
& 24.67 & 0.822 & 0.089 \\

\textbf{Ours}
& \cellcolor{red!25}24.62 & \cellcolor{red!25}0.919 & \cellcolor{red!25}0.041
& \cellcolor{red!25}33.64 & \cellcolor{red!25}0.934 & \cellcolor{red!25}0.073
& \cellcolor{yellow!25}26.46 & \cellcolor{red!25}0.916 & \cellcolor{red!25}0.031
& \cellcolor{red!25}27.90 & \cellcolor{red!25}0.923 & \cellcolor{red!25}0.049
& \cellcolor{red!25}27.29 & \cellcolor{red!25}0.828 & 0.086
& \cellcolor{yellow!25}27.98 & \cellcolor{red!25}0.904 & \cellcolor{red!25}0.056 \\
\hline

+R-LOD
& 23.27 & 0.880 & 0.060
& 31.78 & 0.902 & 0.103
& 24.90 & 0.883 & 0.041
& 24.91 & 0.860 & 0.077
& 27.03 & 0.812 & 0.078
& 26.38 & 0.867 & 0.072 \\

+RPM
& 20.88 & 0.826 & 0.073
& 30.78 & 0.906 & 0.087
& 24.44 & 0.864 & 0.047
& 23.64 & 0.848 & 0.076
& 24.32 & 0.706 & 0.121
& 24.81 & 0.830 & 0.081 \\
\bottomrule
\end{tabular}
\caption{Quantitative comparisons of novel view synthesis on SMVP3D~\cite{Han2024NeRSP}. We color best and second results as \colorbox{red!25}{\textbf{1st}} and \colorbox{yellow!25}{\textbf{2nd}}. Our method achieves the best SSIM $\uparrow$ and LPIPS $\downarrow$ with highly competitive PSNR $\uparrow$.}
\label{tab:smvp3d_results}
\end{table*}

\begin{table*}[t]
\centering
\small
\setlength{\tabcolsep}{1.5pt}
\renewcommand{\arraystretch}{1.0}
\setlength{\aboverulesep}{0pt}
\setlength{\belowrulesep}{0pt}

\begin{tabular}{l ccc ccc | ccc ccc ccc | ccc}
\toprule
\multicolumn{1}{c}{\multirow{3}{*}{\textbf{Method}}}
& \multicolumn{6}{c|}{\textbf{RMVP3D}~\cite{Han2024NeRSP}}
& \multicolumn{9}{c|}{\textbf{PANDORA}~\cite{dave2022pandora}}
& \multicolumn{3}{c}{\multirow{2}{*}{\textbf{Mean}}} \\
\cmidrule{2-7} \cmidrule{8-16}

& \multicolumn{3}{c}{\textbf{SHISA}}
& \multicolumn{3}{c|}{\textbf{FROG}}
& \multicolumn{3}{c}{\textbf{OWL}}
& \multicolumn{3}{c}{\textbf{VASE}}
& \multicolumn{3}{c|}{\textbf{GNOME}}
& \multicolumn{3}{c}{} \\
\cmidrule(lr){2-4} \cmidrule(lr){5-7} \cmidrule(lr){8-10} \cmidrule(lr){11-13} \cmidrule(lr){14-16}

& PSNR & SSIM & LPIPS
& PSNR & SSIM & LPIPS
& PSNR & SSIM & LPIPS
& PSNR & SSIM & LPIPS
& PSNR & SSIM & LPIPS
& PSNR & SSIM & LPIPS \\
\midrule

PANDORA
& 21.64 & 0.840 & 0.044
& 24.99 & 0.882 & 0.031
& 28.66 & \cellcolor{yellow!25}0.931 & \cellcolor{red!25}0.046
& 28.54 & \cellcolor{red!25}0.950 & \cellcolor{red!25}0.045
& \cellcolor{yellow!25}30.06 & \cellcolor{red!25}0.953 & \cellcolor{red!25}0.034
& 26.78 & \cellcolor{yellow!25}0.911 & \cellcolor{red!25}0.040 \\

NeRSP
& \cellcolor{yellow!25}25.05 & \cellcolor{yellow!25}0.864 & \cellcolor{yellow!25}0.039
& \cellcolor{yellow!25}29.38 & \cellcolor{yellow!25}0.911 & \cellcolor{yellow!25}0.028
& 26.11 & 0.817 & 0.115
& 26.67 & 0.855 & 0.075
& \cellcolor{red!25}32.11 & 0.926 & \cellcolor{yellow!25}0.047
& \cellcolor{yellow!25}27.86 & 0.874 & 0.061 \\

PolGS
& 22.03 & 0.850 & 0.042
& 26.10 & 0.881 & 0.040
& \cellcolor{yellow!25}29.22 & 0.891 & 0.097
& \cellcolor{yellow!25}30.40 & 0.908 & 0.065
& 28.85 & 0.919 & 0.062
& 27.32 & 0.890 & 0.061 \\

\textbf{Ours}
& \cellcolor{red!25}25.72 & \cellcolor{red!25}0.928 & \cellcolor{red!25}0.023
& \cellcolor{red!25}29.40 & \cellcolor{red!25}0.945 & \cellcolor{red!25}0.020
& \cellcolor{red!25}30.45 & \cellcolor{red!25}0.932 & \cellcolor{yellow!25}0.063
& \cellcolor{red!25}32.23 & \cellcolor{yellow!25}0.939 & \cellcolor{yellow!25}0.051
& 29.52 & \cellcolor{yellow!25}0.938 & 0.050
& \cellcolor{red!25}29.47 & \cellcolor{red!25}0.936 & \cellcolor{yellow!25}0.041 \\
\hline

+R-LOD
& 24.57 & 0.902 & 0.031
& 28.27 & 0.923 & 0.031
& 30.15 & 0.911 & 0.078
& 31.68 & 0.931 & 0.055
& 29.43 & 0.928 & 0.050
& 28.82 & 0.919 & 0.049 \\

+RPM
& 21.03 & 0.829 & 0.049
& 25.72 & 0.872 & 0.037
& 28.66 & 0.906 & 0.075
& 29.22 & 0.906 & 0.064
& 28.77 & 0.923 & 0.051
& 26.68 & 0.887 & 0.055 \\
\bottomrule
\end{tabular}

\caption{Quantitative novel view synthesis comparisons on RMVP3D and PANDORA datasets. We highlight best and second results as \colorbox{red!25}{\textbf{1st}} and \colorbox{yellow!25}{\textbf{2nd}}. Our proposed method outperforms existing polarization-based reconstruction techniques.}
\label{tab:RMVP3D_results}
\end{table*}

\begin{table*}[t]
\centering
\small
\setlength{\tabcolsep}{3pt}
\renewcommand{\arraystretch}{1.0}
\setlength{\aboverulesep}{0pt}
\setlength{\belowrulesep}{0pt}

\begin{tabular}{l cc cc cc cc cc | cc cc | cc|c}
\toprule
\multicolumn{1}{c}{\multirow{3.3}{*}{\textbf{Method}}}
& \multicolumn{10}{c|}{\textbf{SMVP3D}~\cite{Han2024NeRSP}}
& \multicolumn{4}{c|}{\textbf{RMVP3D}~\cite{Han2024NeRSP}}
& \multicolumn{2}{c|}{\multirow{2.3}{*}{\textbf{Mean}}} 
& \multirow{3.3}{*}{\textbf{time}} \\
\cmidrule{2-11} \cmidrule{12-15}

& \multicolumn{2}{c}{\textbf{SQUIRREL}}
& \multicolumn{2}{c}{\textbf{SNAIL}}
& \multicolumn{2}{c}{\textbf{DAVID}}
& \multicolumn{2}{c}{\textbf{HEDGEHOG}}
& \multicolumn{2}{c|}{\textbf{DRAGON}}
& \multicolumn{2}{c}{\textbf{SHISA}}
& \multicolumn{2}{c|}{\textbf{FROG}}
& \multicolumn{2}{c|}{} \\
\cmidrule(lr){2-3} \cmidrule(lr){4-5} \cmidrule(lr){6-7} \cmidrule(lr){8-9} \cmidrule(lr){10-11} \cmidrule(lr){12-13} \cmidrule(lr){14-15}

& \textbf{MAE} & \textbf{CD}
& \textbf{MAE} & \textbf{CD}
& \textbf{MAE} & \textbf{CD}
& \textbf{MAE} & \textbf{CD}
& \textbf{MAE} & \textbf{CD}
& \textbf{MAE} & \textbf{CD}
& \textbf{MAE} & \textbf{CD}
& \textbf{MAE} & \textbf{CD} \\
\midrule

PANDORA
& 15.86 & 11.92
& 11.18 & 13.97
& 15.17 & 9.29
& 8.21 & 12.50
& \cellcolor{yellow!25}18.52 & 9.85
& 14.07 & 9.05
& 16.44 & \cellcolor{yellow!25}7.66
& 14.21 & 10.61 
& 10h \\

NeRSP
& \cellcolor{red!25}4.07 & \cellcolor{red!25}3.13
& \cellcolor{red!25}2.83 & \cellcolor{red!25}4.24
& \cellcolor{red!25}7.91 & \cellcolor{red!25}2.91
& \cellcolor{red!25}3.43 & \cellcolor{red!25}3.87
& \cellcolor{red!25}7.38 & \cellcolor{red!25}2.62
& \cellcolor{red!25}7.66 & \cellcolor{red!25}2.95
& 15.71 & \cellcolor{red!25}7.24
& \cellcolor{red!25}7.00 & \cellcolor{red!25}3.85 
& 10h \\

PolGS
& 10.25 & 7.10
& 9.73 & 11.02
& 15.36 & 5.51
& 10.45 & 9.12
& 25.43 & 7.70
& \cellcolor{yellow!25}11.02 & 7.19
& \cellcolor{red!25}14.37 & 8.91
& 13.80 & 8.08 
& 0.12h \\

\textbf{Ours}
& \cellcolor{yellow!25}6.78 & \cellcolor{yellow!25}5.95
& \cellcolor{yellow!25}8.11 & \cellcolor{yellow!25}9.34
& \cellcolor{yellow!25}11.57 & \cellcolor{yellow!25}4.63
& \cellcolor{yellow!25}6.09 & \cellcolor{yellow!25}7.85
& 20.24 & \cellcolor{yellow!25}6.18
& 11.19 & \cellcolor{yellow!25}6.13
& \cellcolor{yellow!25}14.56 & 8.58
& \cellcolor{yellow!25}11.22 & \cellcolor{yellow!25}6.95 
& 0.16h \\
\midrule

+R-LOD
& 8.12 & 6.71
& 9.32 & 10.83
& 14.25 & 5.33
& 9.13 & 8.82
& 19.66 & 6.61
& 10.27 & 6.35
& 14.12 & 8.81
& 12.12 & 7.64 
& 0.18h \\

+RPM
& 10.28 & 6.78
& 8.96 & 10.18
& 14.44 & 5.12
& 9.18 & 8.49
& 28.04 & 7.37
& 17.26 & 6.87
& 15.42 & 8.34
& 14.80 & 7.59 
& 0.16h \\
\bottomrule
\end{tabular}

\caption{Quantitative geometry comparison on SMVP3D~\cite{Han2024NeRSP} and RMVP3D~\cite{Han2024NeRSP}, evaluated by mean angular error (MAE $\downarrow$) in degrees and Chamfer distance (CD $\downarrow$) in millimeter (mm), together with the time consumed. Best and second results are highlighted as \colorbox{red!25}{\textbf{1st}} and \colorbox{yellow!25}{\textbf{2nd}}, respectively.}
\label{tab:mae_cd_results}
\end{table*}

\subsection{Experimental Settings}
\textbf{Datasets.} We evaluate our method on three polarimetric benchmark datasets for reflective surface reconstruction, including the synthetic dataset $\mathrm{S M V P 3 D}$ and the real-world dataset $\mathrm{R M V P 3 D}$ from NeRSP~\cite{Han2024NeRSP}, other real-world scenes from PANDORA~\cite{dave2022pandora}, where PANDORA lacks ground-truth geometry.

\noindent\textbf{Evaluation metrics.} We employ standard image quality metrics to quantify the fidelity of rendered images: PSNR, SSIM, and LPIPS. To evaluate surface reconstruction, we also report the mean angular error (MAE) for surface normal estimations and the Chamfer Distance (CD) to assess the geometric accuracy of the reconstructed shape. Following PolGS~\cite{han2025polgs}, we obtain the mesh from the point cloud using Poisson surface reconstruction for evaluation.

\noindent\textbf{Baselines.} We compare our method with state-of-the-art polarization-based methods for reflective surface reconstruction: PANDORA~\cite{dave2022pandora} and NeRSP~\cite{Han2024NeRSP} as leading SDF-based approaches, and PolGS~\cite{han2025polgs} as the GS-based framework.

\noindent\textbf{Implementation Details.} All our experiments are conducted on a NVIDIA RTX 4090 GPU with 24GB memory. We implement our method in PyTorch and optimize it with Adam for 15k training iterations. We also adopt the same warm-up strategy as PolGS~\cite{han2025polgs}.

\subsection{Comparisons on synthetic dataset}
We compare the rendering quality and surface reconstruction performance of our method against polarization-based baselines on the five reflective scenes from the $\mathrm{S M V P 3 D}$ dataset~\cite{Han2024NeRSP}. As shown in Table~\ref{tab:smvp3d_results}, our method achieves superior results in terms of SSIM and LPIPS while attaining a highly competitive mean PSNR. Qualitative comparisons are illustrated in Fig.~\ref{fig:rendering_comparison}. In the \textbf{DAVID} scene, we observe that the SDF-based methods, such as PANDORA~\cite{dave2022pandora} and NeRSP~\cite{Han2024NeRSP}, struggle to faithfully render specular highlights on the smooth surface. While the explicit-based baseline PolGS~\cite{han2025polgs} exhibits severe artifacts within complex concave structures and fails to capture sharp specular features due to inadequate modeling of illumination-surface interactions. In contrast, our method efficiently recovers realistic specular highlights and high-frequency details on those challenging areas by leveraging R-LOD illumination model and polarized RPM-Surfel densification strategy.

For geometric performance, as reported in Table~\ref{tab:mae_cd_results}, we achieve much better reconstruction quality than PolGS~\cite{han2025polgs}, delivering massive reductions in both MAE and CD metrics. From the visual normal comparison shown in Fig.~\ref{fig:normal_comparison}, we can see that NeRSP~\cite{Han2024NeRSP} demonstrates an exceptional capability to model accurate surface geometry. Although PolGS~\cite{han2025polgs} introduces polarimetric information constraints, it still has difficulty in the precise reconstruction of surface normal. Our method significantly improves the geometric surface fidelity of the explicit PolGS~\cite{han2025polgs}, substantially narrowing the gap with SDF-based approaches in surface normal estimations.

\subsection{Comparisons on real-world dataset}

\begin{figure}[t]
  \centering
  \includegraphics[width=0.95\linewidth]{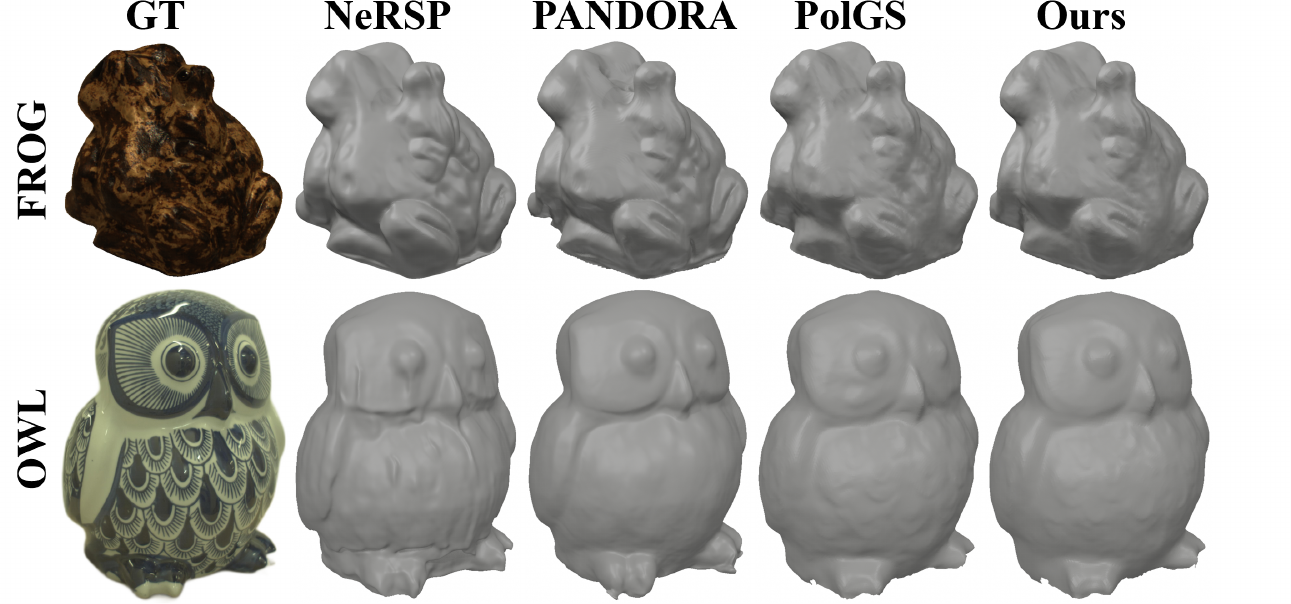}
  \caption{Qualitative mesh reconstruction comparison on RMVP3D and PANDORA datasets.}
  \label{fig:mesh_comparison}
\end{figure}

We further conduct comprehensive evaluations on the real-world $\mathrm{R M V P 3 D}$~\cite{Han2024NeRSP} and PANDORA~\cite{dave2022pandora} datasets. Quantitative results are summarized in Table~\ref{tab:RMVP3D_results} for novel view rendering quality and Table~\ref{tab:mae_cd_results} for geometric reconstruction accuracy. Qualitative comparisons are visualized in Fig.~\ref{fig:rendering_comparison} and Fig.~\ref{fig:mesh_comparison}. Our method achieves the state-of-the-art overall rendering quality without compromising geometric fidelity and accuracy. Our results show that fine texture details of the surface can be well captured by our designed strategy, such as the vase's words on surface. In the \textbf{SHISA} case, we also notice that our method clearly recovers highly reflective surface in the smooth regions. Additionally, the \textbf{FROG} sample demonstrates our method's robustness in reconstructing micro-geometry variations of rough glossy object surfaces compared to PolGS~\cite{han2025polgs}. Overall, these validations confirm the advantage of our approach in delivering high-fidelity reconstructions for diverse reflective materials.

\begin{figure}[ht]
  \centering
  \includegraphics[width=\linewidth]{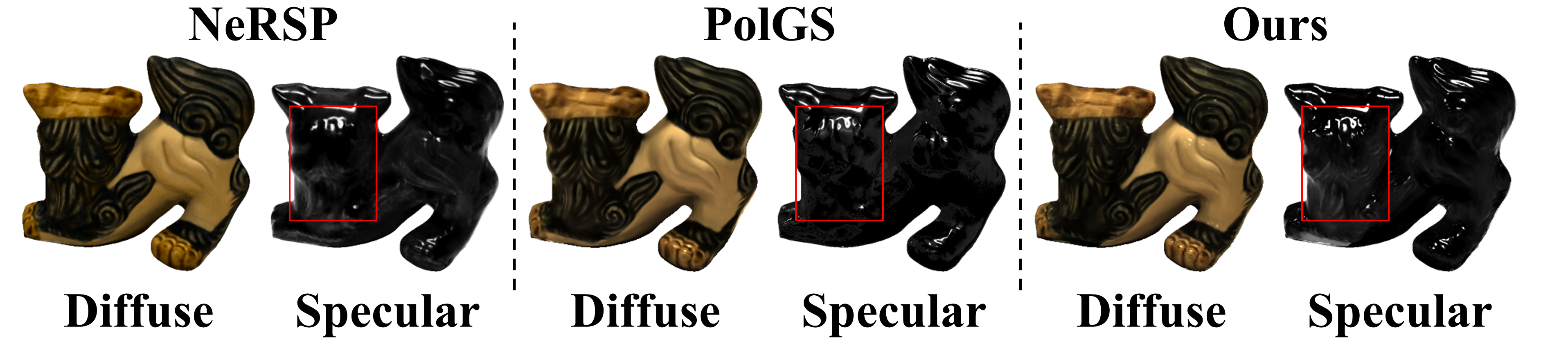}
  \caption{Visualizations of the separated diffuse and specular radiance components with NeRSP, PolGS and Ours.}
  \label{fig:decomposition_comparison}
\end{figure}

\subsection{Radiance Decomposition Analysis}

As shown in Fig.~\ref{fig:decomposition_comparison}, we visualize the separated diffuse and specular radiance components estimated by NeRSP~\cite{Han2024NeRSP}, PolGS~\cite{han2025polgs}, and our method. Specifically, NeRSP~\cite{Han2024NeRSP} relies on MLP-based neural representations to model the environmental lighting, whereas PolGS~\cite{han2025polgs} employs a standard Cubemap encoder derived from 3DGS-DR~\cite{ye2024deferredreflection} to parameterize the incident radiance. Notably, by leveraging the R-LOD illumination model, our framework factorizes roughness-dependent appearance under complex incident illumination and efficiently extracts the missing surface specular highlights, without compromising essential textures.

\subsection{Ablation Study}
To validate the effectiveness of each key component, we conduct comprehensive ablation studies on both synthetic and real-world datasets. The quantitative results for rendering and geometric reconstruction are reported in Tables~\ref{tab:smvp3d_results}, \ref{tab:RMVP3D_results}, and \ref{tab:mae_cd_results}. Based on the baseline PolGS~\cite{han2025polgs}, we first add the R-LOD model (+R-LOD), which consistently improves both rendering quality and geometry reconstruction performance across all scenes. As analyzed in the Method section, the R-LOD module effectively handles the variations in surface reflections caused by material roughness under complex lighting, overcoming the intricate light-surface interactions. 

In addition, we add the Polarized RPM-Surfel densification strategy alone (+RPM). It consistently enhances shape fidelity and refines normal estimation on several scenes, yet degrades the MAE on strongly specular DRAGON and SHISA: without roughness-aware illumination, the densification tends to over-allocate surfels to fit unmodeled specular highlights, distorting the estimated normals. Combined with R-LOD, our full model notably outperforms PolGS overall, confirming the synergistic effect of the two components.

\section{Conclusion}
In this paper, we propose R\textsuperscript{2}-PolGS, a polarimetric Gaussian splatting framework for high-fidelity reflective surface reconstruction. By introducing the R-LOD illumination model and the polarized RPM-Surfel densification strategy, our method successfully enables roughness-dependent appearance factorization under complex lighting and adaptively recovers micro-geometry details. Extensive experiments demonstrate that R\textsuperscript{2}-PolGS delivers state-of-the-art rendering quality and significantly narrows the geometric reconstruction gap with implicit polarization methods, while preserving the high efficiency of 3DGS in about 10 minutes of training.

\section*{Acknowledgments}
We sincerely thank the anonymous AC, SPC and reviewers for their suggestions.
This work was supported by the National Natural Science Foundation of China (62505189, 62275173, 62503338), the Scientific Foundation for Youth Scholars of Shenzhen University \mbox{(868-000001033229)}, and the Guangdong Basic and Applied Basic Research Foundation \mbox{(2026A1515011407)}.

\bibliography{sample-base}

% Append the supplement after the complete bibliography.
\clearpage
% Included by main.tex. Number the figures and table as in the standalone supplement.
\setcounter{figure}{0}
\setcounter{table}{0}
\setcounter{equation}{0}
\setcounter{footnote}{0}

% Full-width title and teaser above the two columns.
\twocolumn[{%
  \vbox{%
    \hsize\textwidth
    \linewidth\hsize
    \vskip 0.625in minus 0.125in
    \centering
    {\LARGE\bfseries Supplementary Material\par}%
    \vskip 0.1in plus 0.5fil minus 0.05in
    {\Large{\textbf{\ifhmode\\\fi}}}%
    \vskip .2em plus 0.25fil
    {\normalsize \begin{minipage}{\textwidth}
    \centering
    \includegraphics[width=0.96\linewidth]{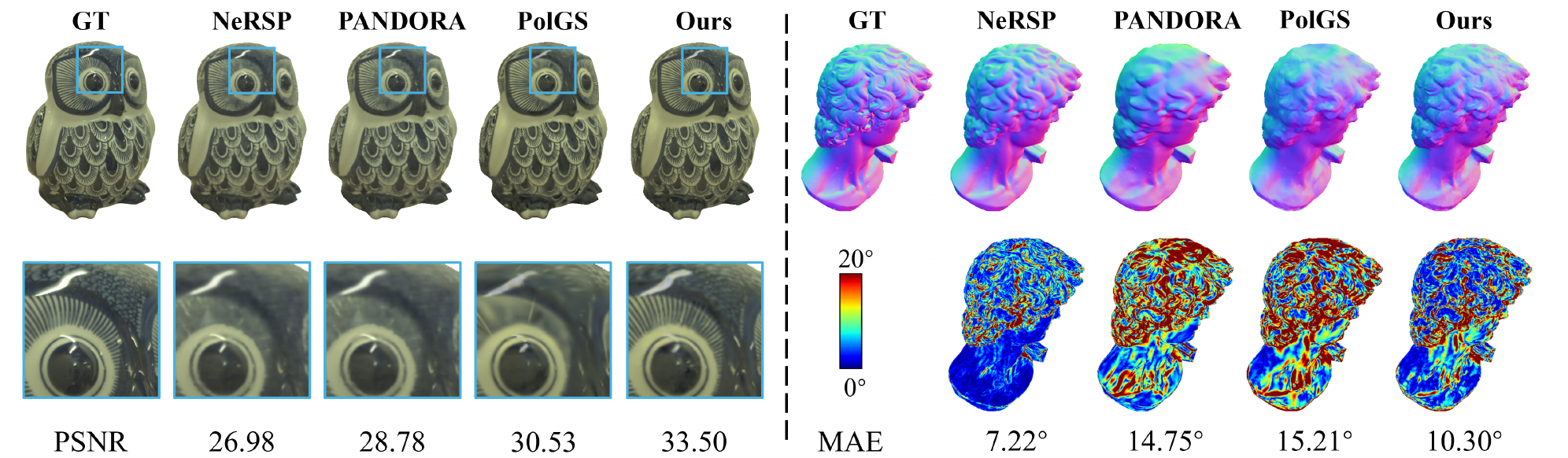}
    \captionof{figure}{Qualitative comparisons on rendering quality (left, OWL) and surface normal estimation (right, DAVID).}
    \label{fig:teaser}
  \end{minipage}\ifhmode\\\fi}%
    \vskip 1em plus 2fil
  }%
}]

\appendix
\section{Appendix}

\subsection{Hyperparameter Details}
\label{sec:hyperparams}

We provide the detailed hyperparameter settings of R\textsuperscript{2}-PolGS to complement the implementation details in the main paper. All training input views of each scene and image resolution follow those of PolGS. The initial 1k iterations serve as a warm-up stage: polarization supervision and deferred rendering are enabled after 1k iterations. Spherical harmonic (SH) coefficients are kept to zero-order. For the R-LOD illumination model, the Mip-Cubemap is constructed with $L_{\max} = 4$ LOD levels, yielding hierarchical environment maps of $16$, $32$, $64$, and $128$ resolutions. For the polarized RPM-Surfel densification strategy, the multi-level polarimetric image pyramid contains $L = 3$ levels, and each stage is divided into $M = 3$ substages. The base densification gradient threshold is set to $\tau = 0.0002$. In the residual-Surfels split, each child surfel is downscaled by the factor $\lambda_{s} = 1.6$ and the opacity of its parent surfel is decayed by $\gamma = 0.3$.

\subsection{Impact of Polarimetric Supervision}
\label{sec:pol_impact}
\enlargethispage{\baselineskip}

We conduct an additional ablation study to systematically validate the contribution of polarimetric cues to the normal recovery of reflective surfaces. Based on our full R\textsuperscript{2}-PolGS framework (denoted as w $\mathcal{L}_{p o l}$), we completely remove the polarimetric supervision (denoted as w/o $\mathcal{L}_{p o l}$), thus optimizing the scene relying on the unpolarized photometric loss. Comparing the visualized normal estimations in Fig.~\ref{fig:without_pol_normal}, we observe that the absence of polarimetric constraints leads to local surface irregularities in regions with complex geometry. These noisy artifacts primarily arise from the shape-radiance ambiguity inherent in reconstruction from unpolarized images alone. In contrast, incorporating multi-view polarimetric information $\mathcal{L}_{p o l}$ consistently reduces the normal estimation errors and helps recover fine-grained geometric details, particularly around the HEDGEHOG's mouth and on the SQUIRREL's forehead.

\par\medskip
\noindent\begin{minipage}{\columnwidth}
  \centering
  \includegraphics[width=\linewidth]{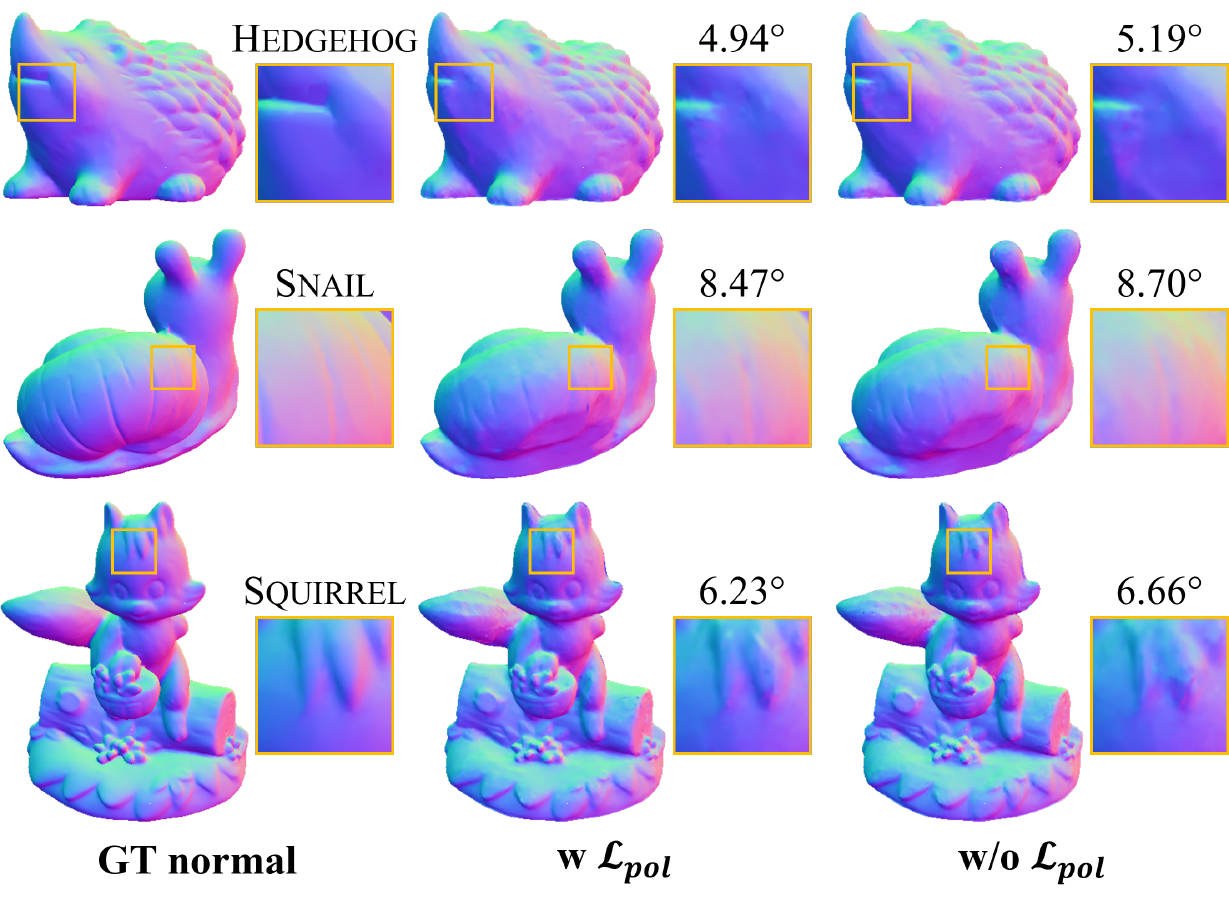}
  \captionof{figure}{Qualitative ablation results on surface normal estimation with and without polarimetric supervision $\mathcal{L}_{p o l}$.}
  \label{fig:without_pol_normal}
\end{minipage}\par\medskip
\enlargethispage{\baselineskip}

For dense views ($>30$), RGB photometric cues can already provide sufficient constraints on textured surfaces, limiting the gains from polarization. As the number of views decreases, polarization provides additional geometric cues that improve normal estimation under limited RGB constraints. We supply quantitative surface normal comparisons in \mbox{Table~\ref{tab:halfview_normal_mae}} on the full model and the full model without $\mathcal{L}_{p o l}$, using half training views.

\par\smallskip
\noindent\begin{minipage}{\columnwidth}
  \centering
  \captionof{table}{Quantitative surface normal comparisons (MAE with degree) with and without polarimetric cue $\mathcal{L}_{p o l}$ under half views.}
  \label{tab:halfview_normal_mae}
  \footnotesize
  \setlength{\tabcolsep}{2pt}
  \begin{tabular*}{\columnwidth}{@{\extracolsep{\fill}}lccccccc@{}}
    \toprule
    & \multicolumn{4}{c}{SMVP3D} & \multicolumn{2}{c}{RMVP3D} & \\
    \cmidrule(lr){2-5}\cmidrule(lr){6-7}
    Method & Snail & David & Hedgehog & Squirrel & Shisa & Frog & Mean \\
    \midrule
    w/o $\mathcal{L}_{p o l}$ & 9.20 & 13.63 & 8.23 & 8.82 & 11.85 & 14.71 & 11.07 \\
    Full model & \textbf{8.60} & \textbf{12.19} & \textbf{7.78} & \textbf{8.15} & \textbf{11.34} & \textbf{14.46} & \textbf{10.42} \\
    \bottomrule
  \end{tabular*}
\end{minipage}\par

% Page 2. Keep the two top panels aligned to the original column width.
\pagebreak
\onecolumn
\noindent
\begin{minipage}[t]{\dimexpr(\textwidth-\columnsep)/2\relax}
  Table~\ref{tab:halfview_normal_mae} shows that integrating $\mathcal{L}_{p o l}$ consistently reduces normal estimation errors under half-view settings, with the largest improvement on DAVID. We further investigate how the effectiveness of polarimetric cues varies with different view densities. As illustrated in Fig.~\ref{fig:david_view_ablation}, we visualize the estimated normals for the DAVID statue under dense (36 views) and sparse (18 views) settings. Consequently, adding $\mathcal{L}_{p o l}$ contributes to more substantial gains in normal recovery by incorporating effective geometric priors, \mbox{especially in fewer views.}
  \par\medskip
  \centering
  \includegraphics[width=\linewidth]{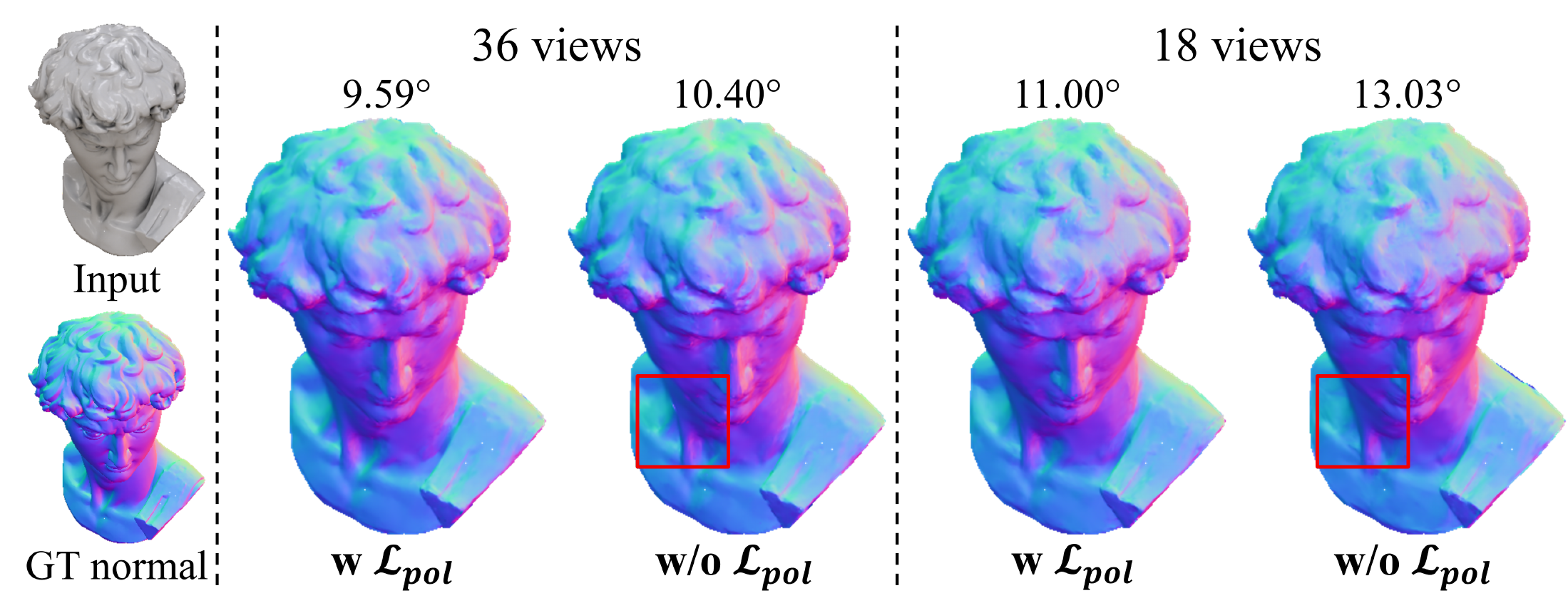}
  \captionof{figure}{Normal recovery comparisons under different view densities, with and without $\mathcal{L}_{p o l}$.}
  \label{fig:david_view_ablation}
\end{minipage}\hfill%
\begin{minipage}[t]{\dimexpr(\textwidth-\columnsep)/2\relax}
\subsection{Additional Qualitative Results}

In this section, we provide additional qualitative results to further demonstrate the effectiveness of our method. Fig.~\ref{fig:teaser} illustrates the visualization results on both novel view synthesis and surface normal estimation. Our method faithfully recovers sharper high-frequency textures and specular details with the highest PSNR on OWL, while notably reducing the normal estimation error on DAVID.

\medskip
\begingroup
\hyphenpenalty=300
\doublehyphendemerits=100000
In addition, Fig.~\ref{fig:more_normal_results} compares more examples of surface normals and error maps using different methods. Our \mbox{R\textsuperscript{2}-PolGS} significantly outperforms PANDORA and achieves much better reconstruction quality compared to PolGS. These qualitative results indicate our method's ability to reconstruct diverse reflective surfaces. Importantly, our approach substantially enhances the performance of surface normal estimation and micro-geometry recovery, resolving the severe geometric distortions and ambiguities in~explicit~PolGS.\par
\endgroup
\end{minipage}\par
\medskip
\noindent\begin{minipage}{\textwidth}
  \centering
  \includegraphics[width=\linewidth]{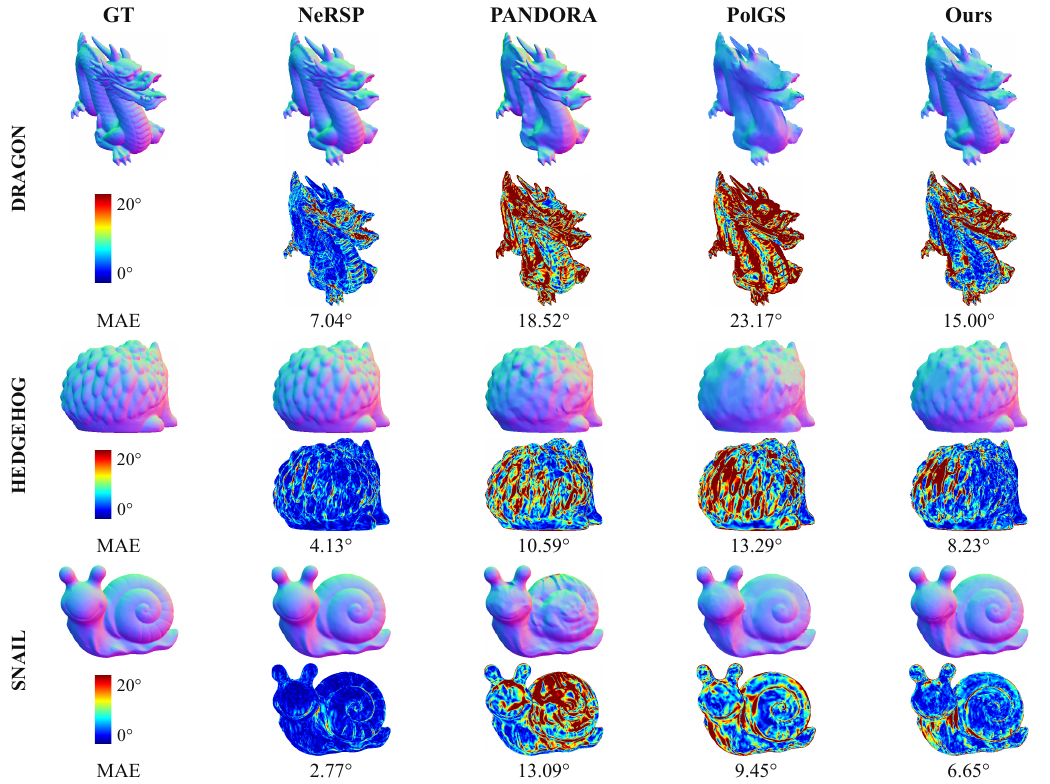}
  \captionof{figure}{Additional qualitative comparisons on surface normal estimation across various reflective objects.}
  \label{fig:more_normal_results}
\end{minipage}\par

\end{document}